\documentclass[10pt,twocolumn,letterpaper]{article}

\usepackage[pagenumbers]{cvpr}      %

\usepackage{cuted} %

\usepackage{currfile} %

\usepackage{caption} %

\usepackage{booktabs}
\usepackage{amsmath,amssymb}
\usepackage{multirow}
\usepackage{microtype}
\usepackage{tikz}

\usepackage{colortbl}
\usepackage{graphicx}
\usepackage{xspace}
\usepackage{enumitem}

\definecolor{oursrow}{RGB}{224,231,255}
\newcommand{\method}{MemAnchor\xspace}

\newcommand{\nmiwo}{MemAnchor w/o PM\xspace}

\definecolor{cvprblue}{rgb}{0.21,0.49,0.74}
\usepackage[pagebackref,breaklinks,colorlinks,allcolors=cvprblue]{hyperref}
\usepackage[capitalize]{cleveref}

\def\confName{CVPR}
\def\confYear{2027}

\title{MemAnchor: Memory-Anchored Denoising for Video World Models}

\author{%
Yunyi Chen$^{1,\dagger}$\quad
Yiyan Xu$^{1}$\quad
Xingrui Wang$^{1}$\quad
Jiahao Wang$^{1}$\\
Hansheng Zeng$^{2}$\quad
Alan Yuille$^{1}$\quad
Yu-Cheng Chou$^{1}$\\[3pt]
{\normalsize $^{1}$Johns Hopkins University\qquad $^{2}$The University of Hong Kong}
}

\begin{document}
\twocolumn[{%
\renewcommand\twocolumn[1][]{#1}%
\maketitle
\begin{center}
\includegraphics[width=\textwidth]{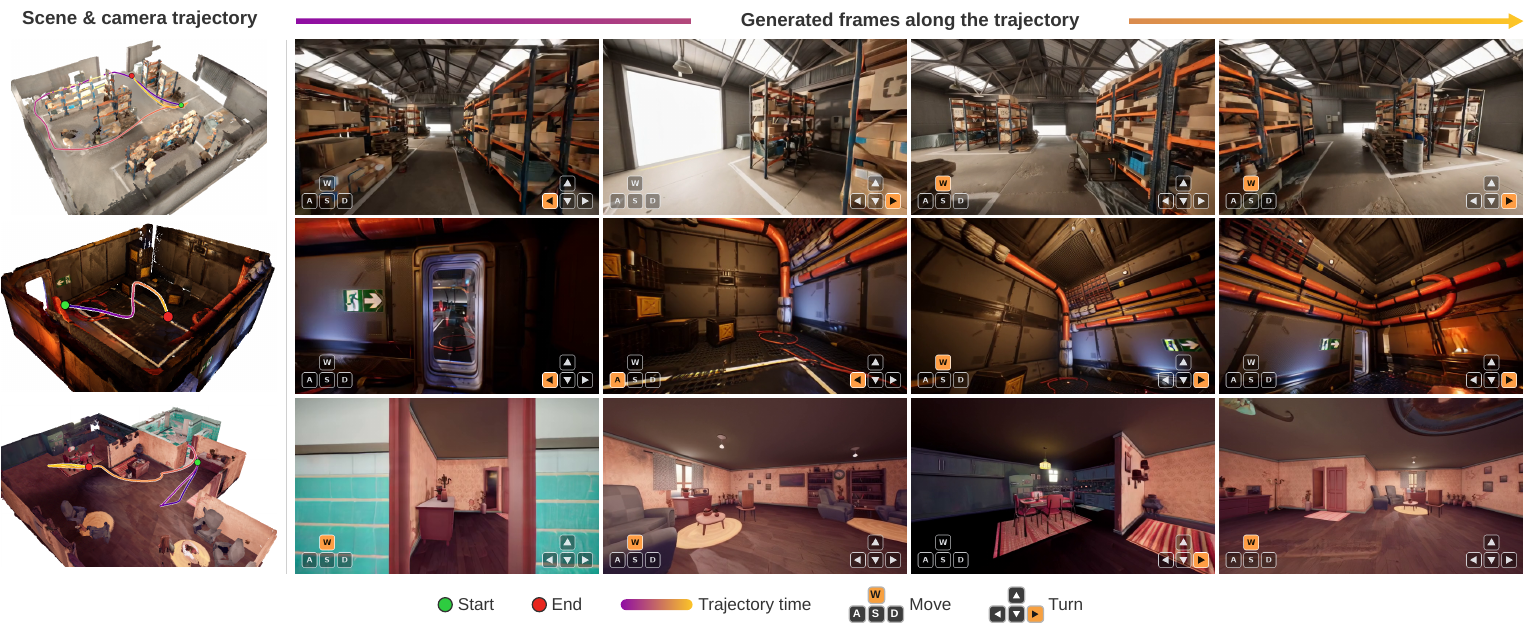}
\captionsetup{hypcap=false}
\captionof{figure}{\textbf{\method keeps a scene consistent along long, action-driven camera trajectories.}
Each row shows one MIND scene. Left: the scene and the camera trajectory, from start (green) to end (red), colored by time. Right: four frames generated by \method along this trajectory, each with the keyboard action that drives the camera (W/A/S/D move, arrow keys turn; active keys are highlighted).}
\captionsetup{hypcap=true}
\label{fig:teaser}
\end{center}
\vspace{2pt}

}]
{\renewcommand{\thefootnote}{$\dagger$}\footnotetext{Work done during an internship at Johns Hopkins University.}}
\begin{abstract}
Interactive video world models generate scenes in response to user actions. To maintain a consistent world, previously observed regions should retain their appearance when revisited, even after long rollouts.
Existing memory-augmented models condition the generator on retrieved history, yet revisited regions still exhibit visual drift.
We propose \textbf{\method}, a memory-anchored denoising framework that treats reprojected history as a partial observation of the target view. 
Alongside historical context frames, \method builds a target-aligned latent memory canvas by reprojecting a source frame using depth and camera pose, then filling missing regions with patch-level memory from a 3D point bank.
On covered patches, the canvas is noised to match the current denoising level and blended directly into the latent being denoised.
An annealed schedule progressively reduces anchoring strength to zero during early denoising, using memory to stabilize scene layout while leaving later steps to refine visual details without further canvas injection.
We fine-tune \method with self-generated memory, without changing the architecture or adding context tokens. On both first- and third-person MIND, \method achieves the best memory consistency, improving PSNR over the strongest published baseline by 3.69\,dB and 1.05\,dB, respectively.

\end{abstract}

\section{Introduction}
\label{sec:intro}

Interactive video world models offer a promising way to simulate environments for games and embodied agents~\cite{bruce2024genie,valevski2025gamengen}. These models generate video in response to camera motion and keyboard actions~\cite{he2025matrixgame2,li2025realcam,gao2025adaworld,yu2025gamefactory,cami2v}.
Their usefulness as simulators depends on maintaining a consistent environment across these interactions, including when an agent returns to a region explored earlier~\cite{lu2024genex,voyager,wu2025geometry}.
As earlier observations leave the model's finite temporal context, the model increasingly relies on self-generated frames, whose accumulated errors can cause revisited regions to drift from their original appearance~\cite{zhang2025framepack,huang2025self,huang2025memory,chen2024diffusion,yin2025slow,song2025history}.

Memory-augmented world models preserve access to earlier observations beyond the temporal window by retaining history and retrieving relevant information for generation~\cite{yu2025cam,po2025ssm,wei2026gim,chou2026captain,xiao2025worldmem,li2025vmem,hong2025relic,sun2025worldplay,wu2025video}.
Spatial memory methods further align retrieved history with the target view through geometric reprojection~\cite{yu2026mosaicmem,alaya2026alayaworld}.
Despite this alignment, the target latent is still initialized from noise, and memory guides denoising only through the generator's conditioning inputs~\cite{ren2025gen3c,wang2025evoworld}.
Previously observed regions can therefore be regenerated with a different layout, even when their earlier appearance is available (\cref{tab:main}).
This gap between retrieving observed content and reproducing it motivates anchoring the noisy latent directly to aligned memory.

We treat aligned history as a partial observation of the target frame, using the observed content to constrain the noisy sampling state directly~\cite{meng2022sdedit,lugmayr2022repaint,you2025nvssolver,hou2025camtrol,zhou2025latent}.
However, depth estimation errors can misplace reprojected content in the target view~\cite{you2025nvssolver}, while self-generated history may retain artifacts from earlier predictions.
Enforcing agreement with such memory throughout sampling risks copying these errors into the output.
Since diffusion models establish scene layout early in denoising~\cite{choi2022perception,balaji2022ediffi}, direct memory constraints need not remain active during the later refinement of visual details.
Our principle is therefore to \emph{anchor layout with memory and leave detail refinement to the generator}.

These observations motivate \textbf{\method}, a memory-anchored denoising framework that directly constrains generation with a target-aligned memory canvas.
For each target view, \method reprojects a source frame using depth and camera pose, providing a coherent frame-level reference.
Since a single frame cannot cover every previously observed region visible from the target, patch-level retrieval supplements this reference with content from a 3D point bank~\cite{yu2026mosaicmem}.
Together, these two granularities form a canvas with a mask identifying the locations covered by memory.

During sampling, \method noises the canvas to match the current denoising level and blends it directly into the covered latent patches.
An annealed schedule confines this anchoring to the early, high-noise steps and progressively reduces its strength to zero.
Subsequent steps refine the prediction without further canvas injection, while uncovered locations remain available for synthesis throughout sampling.
To improve the generator's robustness to imperfect canvases during long rollouts, we fine-tune the backbone with memory that includes its own earlier generations~\cite{huang2025self,huang2025memory}.
This adaptation requires no architectural changes or additional context tokens, since the anchoring operation modifies the sampling state directly.

We evaluate \method on first-person and third-person MIND~\cite{ye2026mind}, measuring memory consistency, action accuracy, and visual quality.
In the first-person setting, \method achieves 17.09\,dB PSNR and 0.453 LPIPS, compared with 13.40\,dB and 0.630 for GIM-World, the strongest published memory baseline in our evaluation (\cref{tab:main}).

In the third-person setting, it also achieves the best results on all four memory metrics, showing that it reproduces previously observed content more faithfully.
To separate the contribution of patch-level memory from differences in the overall system, we additionally compare variants with the same backbone, training data, recipe, and seeds.
Adding patch-level memory improves PSNR from 16.82 to 17.09\,dB.

Our contributions are as follows:
\begin{enumerate}[leftmargin=*,itemsep=1pt,topsep=2pt]
\item We introduce \textbf{memory-anchored denoising}, which directly constrains the noisy latent with reprojected history. An annealed schedule anchors layout during early denoising and leaves later steps free to refine details.
\item We develop a \textbf{dual-granularity memory canvas} that combines a coherent frame-level reference with patches from a 3D point bank. This extends spatial coverage alongside historical context conditioning.
\item We demonstrate improved memory consistency over published baselines on \textbf{first-person and third-person MIND}. Controlled ablations establish the benefits of direct latent anchoring, early denoising constraints, and patch-level memory.
\end{enumerate}

\section{Related work}
\label{sec:related}

\subsection{Memory for video world models}
\label{sec:rw_memory}

Memory mechanisms keep a revisited scene consistent with its earlier appearance once it has left the temporal context of an autoregressive world model~\cite{he2025matrixgame2}, a capability that MIND~\cite{ye2026mind} benchmarks together with action control.
Explicit memories store past observations and retrieve those relevant to the target view: WorldMem~\cite{xiao2025worldmem} and CaM~\cite{yu2025cam} select past frames by field-of-view overlap and append them as context, while VMem~\cite{li2025vmem} and Memory Forcing~\cite{huang2025memory} index history with surfels or a geometry-aware spatial memory to improve what is retrieved; FramePack~\cite{zhang2025framepack} instead keeps past frames in context at decreasing resolution.
Implicit memories instead compress history into a representation of bounded size, such as a compressed frame context~\cite{oshima2025worldpack}, a recurrent state~\cite{po2025ssm}, a hierarchical compressor~\cite{wu2026infiniteworld}, or memory tokens supervised by a camera-queryable geometry head in GIM-World~\cite{wei2026gim}.
These designs mainly differ in what history is kept and how it is retrieved.
In all of them, the retrieved content reaches the generator through its conditioning inputs, and the latent being denoised starts from noise.
\method uses retrieved context frames for global context and anchors denoising to a memory canvas spatially aligned with the target view.
Since it changes neither the network nor its inputs, it can be combined with any context-frame retriever (\cref{sec:exp_retrieval}).

\subsection{Reprojected history as memory}
\label{sec:rw_reprojected}

A related line of work reprojects history into the target view, so that memory is spatially aligned with the frame being generated~\cite{liu2021infinite,viewcrafter}.
GEN3C~\cite{ren2025gen3c} renders a point-cloud cache along the target trajectory, and AlayaWorld~\cite{alaya2026alayaworld} adds such a rendered spatial memory to a compressed temporal memory.
MosaicMem~\cite{yu2026mosaicmem} lifts patches into 3D for localization and retrieval, and AnchorWeave~\cite{wang2026anchorweave} retrieves several per-frame local point clouds to avoid the drift of a single fused reconstruction.
Concurrently, GROME~\cite{yu2026grome} factorizes history into static and dynamic memory and adds the reprojected static memory, without training, as extra keys and values in attention during the first two denoising steps.
These methods supply aligned evidence and differ in how it is built and retrieved; they deliver it through conditioning pathways such as context tokens, control branches or attention.
Unlike these methods, \method writes the reprojected memory directly into the latent being denoised, so that memory takes effect through sampling rather than only through what the network has learned.

\subsection{Constrained diffusion sampling}
\label{sec:rw_constrained}

A separate line of work imposes known content on a diffusion model through its noisy state rather than its inputs.
SDEdit~\cite{meng2022sdedit} noises a guide image to an intermediate level and denoises it, so that the guide sets the coarse structure and the model fills in detail, and RePaint~\cite{lugmayr2022repaint} replaces the known region with a correspondingly noised observation at every reverse step.
For camera-controlled video, NVS-Solver~\cite{you2025nvssolver} blends depth-reprojected views with the denoised estimate under a pose- and noise-adaptive weight, and CamTrol~\cite{hou2025camtrol} starts generation from noised renderings of a point cloud.
These methods are training-free and take their known content from clean, user-given views within a single generation.
\method brings this principle to world-model memory and trains the backbone for it; its known content is not a clean input view but an autoregressive history that grows with the rollout and consists increasingly of the model's own generations.

\section{Method}
\label{sec:method}

 \begin{figure*}[t]
 \centering
 \includegraphics[width=\textwidth]{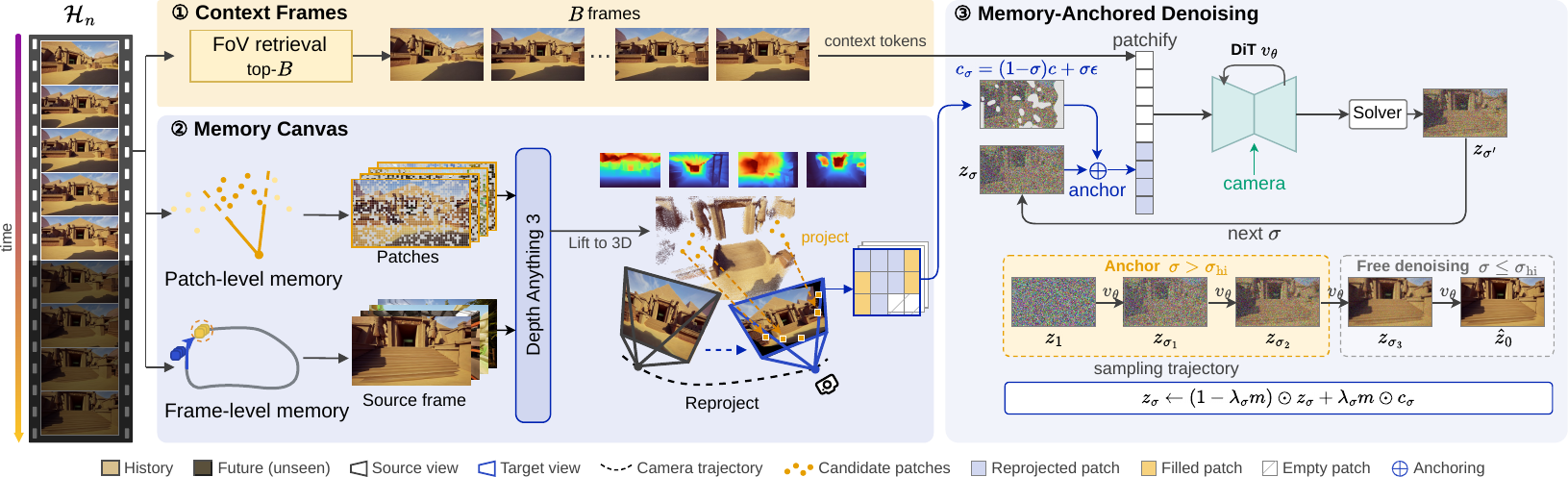}
\caption{\textbf{Overview of \method.}
\textcircled{\tiny 1}~FoV retrieval selects $B$ history frames that maximize view coverage of the target as context tokens (\cref{eq:ctx}).
\textcircled{\tiny 2}~A source frame (\cref{eq:source}) and patches from a 3D point bank are reprojected into each target view with depth from Depth Anything~3~\cite{lin2026da3}, giving a canvas $c$ with coverage mask $m$.
\textcircled{\tiny 3}~In early steps ($\sigma>\sigma_{\mathrm{hi}}$), the noised canvas $c_\sigma$ is blended into $z_\sigma$ on covered patches (\cref{eq:inject}), adding no tokens; later steps denoise freely to the chunk $\hat{z}_0$, which is appended to $\mathcal{H}_n$.}
 \label{fig:overview}
 \end{figure*}

Given the rollout history and future camera poses and actions, \method aims to generate the next video chunk while preserving consistency with previously observed regions. As illustrated in \Cref{fig:overview}, \method employs two complementary memory mechanisms: 1) \emph{Context frames} provide historical observations through in-context conditioning (\cref{sec:retrieval}), leaving the spatial correspondences between historical and target views to be implicitly inferred by the model; 2) \emph{Memory canvas} addresses this limitation by explicitly aligning historical observations with each target view (\cref{sec:canvas}) and directly anchoring the denoising process to the aligned memory (\cref{sec:injection}). To balance long-horizon consistency with generative flexibility, we further introduce an annealed anchoring schedule that progressively relaxes memory constraints during early denoising (\cref{sec:schedule}).

\subsection{Preliminaries}
\label{sec:prelim}

\paragraph{Task Formulation.}
In video world modeling, given the rollout history $\mathcal{H}_n=\{(h_i,P_i)\}$, where $h_i$ and $P_i$ denote the latent and camera pose of each historical frame respectively, a generator $G_\theta$ aims to produce the next video chunk conditioned on the target camera poses $\mathcal{U}_n=\{P_t\}_{t\in\mathcal{T}}$ and actions $\mathcal{A}_n$:
\begin{equation}
\hat{\mathcal{Z}}_n = G_\theta(\mathcal{U}_n, \mathcal{A}_n, \mathcal{H}_n),
\label{eq:rollout}
\end{equation}
where $\mathcal{T}$ denotes the target frame indices. The rollout is initialized with one or more observed frames and proceeds autoregressively, with each generated chunk appended to the history. A \emph{revisit} occurs when a target camera observes a previously visited region. The generated content should remain consistent with historical observations in revisited regions while plausibly synthesizing unseen content.

\paragraph{Backbone.}
We adopt Wan2.1-T2V-1.3B~\cite{wan2025}, a video diffusion transformer~\cite{peebles2023dit} comprising 30 blocks and trained with flow matching~\cite{lipman2023flow}. Given a clean latent $z_0$ and Gaussian noise $\epsilon$, the noisy latent is defined as:
\begin{equation}
z_\sigma = (1-\sigma)\,z_0 + \sigma\,\epsilon, \quad \sigma\in[0,1],
\label{eq:fm}
\end{equation}
where the model $v_\theta$ is optimized to predict the velocity $\epsilon-z_0$. Following MIND-World~\cite{ye2026mind}, we incorporate frame-wise actions into the timestep embeddings through multi-hot encoding for AdaLN modulation. Camera poses are projected from their $3\times4$ extrinsic matrices and added to corresponding latent tokens after self-attention in each transformer block. \method retains the backbone architecture, flow-matching objective, and sampler unchanged.

\subsection{Context frames}
\label{sec:retrieval}

We retrieve history frames based on their Field-of-View (FoV) overlap with the target views. For each history or target frame $i$, let $\mathbf{p}_i$ and $\mathbf{f}_i$ denote its camera position and viewing direction, respectively. We approximate the FoV overlap using camera-pose similarity, combining the dot product of viewing directions with a scene-normalized positional proximity score $\rho(\mathbf{p}_i,\mathbf{p}_t)\in(0,1]$. Since all target frames in a chunk share the same context, we score each history frame $i$ by its average similarity across the target views:
\begin{equation}
s^{\mathrm{ctx}}(i)=\frac{1}{|\mathcal{T}|}\sum_{t\in\mathcal{T}}\big(\mathbf{f}_i^{\top}\mathbf{f}_t+\rho(\mathbf{p}_i,\mathbf{p}_t)\big).
\label{eq:ctx}
\end{equation}
We select $B$ history frames as context, consisting of the most recent frame to maintain temporal continuity and the $B{-}1$ highest-scoring frames to provide relevant multi-view context. For in-context conditioning, their clean latents are arranged chronologically and concatenated with the noisy target latents along the temporal dimension, enabling information exchange through self-attention.

\subsection{Memory canvas}
\label{sec:canvas}

To directly guide denoising with historical observations, we construct a \emph{memory canvas} spatially aligned with the latent grid of each target frame, establishing explicit correspondences between historical and target content. The canvas integrates two levels of memory: 1) \emph{frame-level memory}, which reprojects a selected source frame to establish the primary canvas content; and 2) \emph{patch-level memory}, which retrieves complementary patches from a 3D point bank to fill remaining regions. Both rely on calibrated camera poses from the dataset and monocular depth estimated for each history frame using Depth Anything~3~\cite{lin2026da3}. Throughout, a \emph{patch} refers to a spatial position on the latent grid.

\paragraph{Frame-level memory.}
To establish a spatially coherent foundation for the memory canvas, we prioritize history frames corresponding to previous visits to the target region. Specifically, for each target frame $t$, we exclude the most recent $n_{\mathrm{rec}}$ frames and identify the best source candidate based on camera-pose similarity:
\begin{equation}
\mathrm{src}(t)=\operatorname*{arg\,min}_{i\,\le\, t-n_{\mathrm{rec}}}\; d(\mathbf{p}_i,\mathbf{p}_t)+\beta\,\theta(\mathbf{R}_i,\mathbf{R}_t),
\label{eq:source}
\end{equation}
where $d(\mathbf{p}_i,\mathbf{p}_t)$ measures camera-center distance, $\mathbf{R}_i$ denotes the camera rotation matrix for the history frame $i$, $\theta(\mathbf{R}_i,\mathbf{R}_t)=\arccos\!\big((\operatorname{tr}(\mathbf{R}_i^{\top}\mathbf{R}_t)-1)/2\big)$ is the relative rotation angle, and $\beta$ weights the rotation term. The candidate is used as the source frame if its position and rotation differences are below thresholds $\epsilon_p$ and $\epsilon_a$, respectively; otherwise, we fall back to the most recent history frame.

We then reproject the selected source frame onto the target view using camera poses and estimated depth. For each target patch $g$, let $\Omega_g=\{u | \pi_t(\mathbf{X}_u)\in g\}$ denote the set of source patches projected onto it, where $\mathbf{X}_u$ is the 3D point lifted from source patch $u$ and $\pi_t$ projects these points onto the target view. To handle occlusions, we construct the memory canvas $c$ and its binary coverage mask $m$ by selecting the source patch with the smallest depth in the target camera coordinates:
\begin{equation}
\small
c(g)=h_{\mathrm{src}}\Big(\operatorname*{arg\,min}_{u\in\Omega_g} D_t(\mathbf{X}_u)\Big),\quad
m(g)=\mathbf{1}[\Omega_g\neq\varnothing],
\label{eq:warp}
\end{equation}
where $h_{\mathrm{src}}$ denotes the source frame and $D_t$ measures depth in the target camera coordinates. We call the patches covered by \cref{eq:warp} reprojected patches; uncovered canvas patches are initialized to zero.

\paragraph{Patch-level memory.}
To extend the limited coverage of a single source frame, we incorporate patch-level memory from the rollout history into the memory canvas. Following MosaicMem~\cite{yu2026mosaicmem}, we construct a 3D point bank by lifting each history latent patch to a 3D point using estimated depth and camera poses. Each entry $k$ consists of a 3D point $\mathbf{Y}_k$, its associated latent feature $b_k$, history frame index $t_k$, and depth confidence $\kappa_k$ estimated by Depth Anything~3.

For each uncovered target patch $g$, we identify candidate history patches $\Lambda_g=\{k | \pi_t(\mathbf{Y}_k)\in g\}$. To resolve multiple candidates projected onto the same location, we select a point based on observation recency and depth confidence:
\begin{equation}
k^\ast=\operatorname*{arg\,max}_{k\in\Lambda_g} w(t-t_k,\kappa_k),
\quad c(g)=b_{k^\ast},
\label{eq:fill}
\end{equation}
 where the score $w$ decreases with the temporal distance and increases with depth confidence. We retain a single latent feature rather than averaging multiple candidates to avoid interpolation across observations. For patches with valid candidates, we update the coverage mask to $m(g)=1$, while patches without historical support remain uncovered.

\subsection{Memory-anchored denoising}
\label{sec:injection}

Unlike context frames, the memory canvas is spatially aligned with the target latent, enabling direct guidance of the denoising process. Inspired by diffusion inpainting with known regions~\cite{lugmayr2022repaint}, we treat the canvas as a partial observation of the target view and explicitly anchor the corresponding latent patches to it during denoising.

To match the noise level $\sigma$ of the target latent $z_\sigma$ in \cref{eq:fm}, we first add Gaussian noise to the memory canvas:
\begin{equation}
c_\sigma = (1-\sigma)\,c + \sigma\,\epsilon, \quad \epsilon\sim\mathcal{N}(0,I),
\label{eq:noised_canvas}
\end{equation}
where $c_\sigma$ is the noise-aligned canvas. We then incorporate it into the noisy target latent through spatial blending:
\begin{equation}
\tilde z_\sigma = \mathcal{B}_\sigma(z_\sigma) = (1-\lambda_\sigma m)\odot z_\sigma+\lambda_\sigma\,m\odot c_\sigma,
\label{eq:inject}
\end{equation}
where $\lambda_\sigma\in[0,1]$ controls the anchoring strength and $\odot$ denotes element-wise multiplication. This operation interpolates covered patches toward the memory canvas while leaving uncovered patches unchanged. By directly injecting memory into the target latent, this design requires no architectural changes or additional context tokens. In \Cref{sec:exp_access}, we compare memory anchoring with in-context conditioning that uses the same memory canvas.

\subsection{Annealed anchoring schedule}
\label{sec:schedule}

During long autoregressive rollouts, generation errors may accumulate as the history increasingly consists of model-generated frames, leading to imperfect memory canvases. Persistent anchoring throughout denoising may propagate previous errors into the generated video. To mitigate this issue, we leverage the coarse-to-fine nature of diffusion generation, where early high-noise steps primarily establish scene structure, while later steps refine visual details. We therefore introduce an annealed anchoring schedule that progressively relaxes memory constraints, allowing the generative prior to refine the output without excessive reliance on imperfect memory. Specifically, we define the anchoring strength as:
\begin{equation}
\lambda_\sigma = s\left[\frac{\sigma-\sigma_{\mathrm{hi}}}{1-\sigma_{\mathrm{hi}}}\right]_+^{\gamma},
\label{eq:schedule}
\end{equation}
where $s$ is the initial anchoring strength, $\gamma$ controls the annealing curve, $\sigma_{\mathrm{hi}}$ specifies the cutoff noise level, and $[x]_+=\max(x,0)$. As the noise level decreases, $\lambda_\sigma$ gradually decays from $s$ to zero, restricting memory anchoring to early denoising steps ($\sigma>\sigma_{\mathrm{hi}}$). With our $50$-step sampler, anchoring is active for approximately the first $10$ denoising steps. We further evaluate this design against alternative anchoring schedules in \cref{sec:exp_schedule}.

\subsection{Training and inference}
\label{sec:training}

\paragraph{Training.}
To adapt the backbone to memory-anchored denoising, we fine-tune all backbone parameters using context frames for in-context conditioning and memory canvas for memory anchoring, while keeping the depth estimator frozen. Given the memory-anchored latent $\tilde z_\sigma$ defined in \cref{eq:inject}, the model is trained with the flow-matching loss:
\begin{equation}
\mathcal{L}=\mathbb{E}_{\sigma,\epsilon}\,\big\lVert v_\theta(\tilde z_\sigma,\sigma;\,\mathcal{C},\mathcal{U},\mathcal{A})-(\epsilon-z_0)\big\rVert_2^2,
\label{eq:loss}
\end{equation}
where $\mathcal{C}$ denotes the context frames, and $\mathcal{U}$ and $\mathcal{A}$ denote the target camera poses and actions, respectively.

During autoregressive rollouts, model-generated frames are progressively appended to the initially observed history, which may introduce accumulated errors into the memory canvas. To account for such imperfect memory during training, we introduce a \emph{self-generated memory curriculum}. Specifically, we periodically refresh a cache of rollouts generated by the current model. For each target frame, memory anchoring is always active if the selected source frame belongs to the initial observations. Otherwise, we disable memory anchoring with a probability of $p_t$. Since rollouts from early checkpoints are less reliable, we gradually decrease $p_t$ during training to progressively increase exposure to self-generated memory.

\paragraph{Inference.}
During inference, we apply memory anchoring for each denoising step. Specifically, for a step from $\sigma$ to $\sigma'$, the target latent is updated as
\begin{equation}
z_{\sigma'} = \mathcal{B}_{\sigma'}\big(z_\sigma+(\sigma'-\sigma)\,v_\theta(z_\sigma,\sigma)\big),
\label{eq:sample}
\end{equation}
where $\mathcal{B}_{\sigma'}$ is the memory anchoring operator defined in \cref{eq:inject}, with anchoring strength $\lambda_{\sigma'}$ following \cref{eq:schedule}.

\section{Experiments}
\label{sec:exp}

\begin{table*}[t]
\centering

\caption{\textbf{\method achieves the best memory consistency on both views of MIND.}
Memory metrics compare generated and ground-truth frames after the mark time; action metrics measure relative pose errors of the generated camera trajectories; Aes.\ and Img.\ are aesthetic and imaging scores.
$^\dagger$Results from MIND~\cite{ye2026mind}; $^\ddagger$results from GIM-World~\cite{wei2026gim}; both are evaluated under the MIND protocol (\cref{sec:exp_setup}).
GIM-World's Aes.\ and Img.\ scores are not reported and are computed by us from its released checkpoint.
$^\ast$Our runs with the same backbone, data and protocol, averaged over three seeds; w/o PM uses frame-level memory only, without patch-level memory.
Best results are in \textbf{bold}, second-best \underline{underlined} within each view; -- not reported.}
\label{tab:main}
\footnotesize
\setlength{\tabcolsep}{2.6pt}
\resizebox{\textwidth}{!}{%
\begin{tabular}{l ccccccccp{4.8pt}cccccccc}
\toprule
\multirow{3}{*}{Method} & \multicolumn{8}{c}{First-person view} & & \multicolumn{8}{c}{Third-person view} \\
\cmidrule(lr){2-9}\cmidrule(lr){11-18}
& \multicolumn{4}{c}{Memory} & \multicolumn{2}{c}{Action} & \multicolumn{2}{c}{Visual} & & \multicolumn{4}{c}{Memory} & \multicolumn{2}{c}{Action} & \multicolumn{2}{c}{Visual} \\
\cmidrule(lr){2-5}\cmidrule(lr){6-7}\cmidrule(lr){8-9}\cmidrule(lr){11-14}\cmidrule(lr){15-16}\cmidrule(lr){17-18}
& MSE$\downarrow$ & PSNR$\uparrow$ & SSIM$\uparrow$ & LPIPS$\downarrow$ & Trans.$\downarrow$ & Rot.$\downarrow$ & Aes.$\uparrow$ & Img.$\uparrow$ &
& MSE$\downarrow$ & PSNR$\uparrow$ & SSIM$\uparrow$ & LPIPS$\downarrow$ & Trans.$\downarrow$ & Rot.$\downarrow$ & Aes.$\uparrow$ & Img.$\uparrow$ \\
\midrule
\multicolumn{18}{c}{\textit{Explicit memory}} \\
\midrule
Matrix-Game 2.0$^\dagger$ & 0.1188 & -- & -- & -- & 0.0265 & 0.6914 & 0.4302 & \underline{0.5180} & & 0.1404 & -- & -- & -- & 0.0622 & 0.9031 & 0.4236 & \underline{0.4857} \\
MIND-World$^\dagger$ & 0.1035 & -- & -- & -- & 0.0384 & 0.5534 & 0.4590 & \textbf{0.5702} & & 0.1042 & -- & -- & -- & 0.0321 & 0.3328 & 0.5300 & \textbf{0.5673} \\
FramePack$^\ddagger$ & 0.0764 & 12.04 & 0.3763 & 0.7062 & 0.0269 & 0.6536 & -- & -- & & 0.0735 & 12.23 & 0.3957 & 0.6770 & \underline{0.0145} & \underline{0.2852} & -- & -- \\
Context-as-Memory$^\ddagger$ & 0.0706 & 12.50 & 0.3917 & 0.6953 & 0.0235 & 0.5697 & -- & -- & & 0.0671 & 12.81 & 0.4051 & 0.6480 & 0.0241 & 0.4385 & -- & -- \\
\midrule
\multicolumn{18}{c}{\textit{Implicit memory}} \\
\midrule
SSM$^\ddagger$ & 0.0796 & 11.96 & 0.3953 & 0.7439 & 0.0379 & 0.6702 & -- & -- & & 0.0928 & 11.76 & 0.4037 & 0.6830 & 0.0201 & 0.2971 & -- & -- \\
GIM-World$^\ddagger$ & 0.0614 & 13.40 & 0.4135 & 0.6304 & 0.0247 & 0.4126 & 0.5332 & 0.4538 & & 0.0605 & 13.58 & 0.4303 & \underline{0.5974} & \textbf{0.0106} & \textbf{0.1588} & \underline{0.5854} & 0.4650 \\
\midrule
\multicolumn{18}{c}{\textit{Ours}} \\
\midrule
\rowcolor{oursrow} \nmiwo$^\ast$ & \underline{0.0288} & \underline{16.82} & \underline{0.5466} & \underline{0.4565} & \underline{0.0170} & \textbf{0.2640} & \textbf{0.5825} & 0.4880 & & \underline{0.0477} & \underline{14.43} & \underline{0.4821} & 0.6133 & 0.0520 & 0.4678 & 0.5661 & 0.4341 \\
\noalign{\vskip 2pt}
\rowcolor{oursrow} \method$^\ast$ & \textbf{0.0268} & \textbf{17.09} & \textbf{0.5520} & \textbf{0.4530} & \textbf{0.0162} & \underline{0.2742} & \underline{0.5801} & 0.4931 & & \textbf{0.0474} & \textbf{14.63} & \textbf{0.4904} & \textbf{0.5824} & 0.0506 & 0.3432 & \textbf{0.5919} & 0.4421 \\
\bottomrule
\end{tabular}}
\end{table*}

\begin{figure*}[t]
\centering
\definecolor{figyel}{RGB}{255,214,10}\definecolor{figred}{RGB}{255,69,58}
\newcommand{\qh}{\makebox[0.333\linewidth]{\scriptsize Ground truth}\makebox[0.333\linewidth]{\scriptsize GIM-World~\cite{wei2026gim}}\makebox[0.333\linewidth]{\scriptsize\textbf{\method (ours)}}}
\setlength{\tabcolsep}{1pt}
\renewcommand{\arraystretch}{0.6}
\begin{tabular}{c@{\hspace{8pt}}c}
\parbox{0.48\linewidth}{\centering\scriptsize\textbf{First-person view}} & \parbox{0.48\linewidth}{\centering\scriptsize\textbf{Third-person view}} \\[1pt]
\parbox{0.48\linewidth}{\qh} & \parbox{0.48\linewidth}{\qh} \\[2pt]
\includegraphics[width=0.48\linewidth]{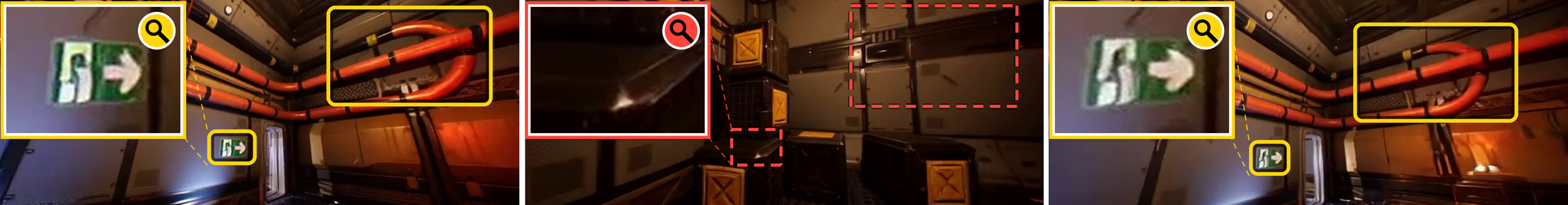} & \includegraphics[width=0.48\linewidth]{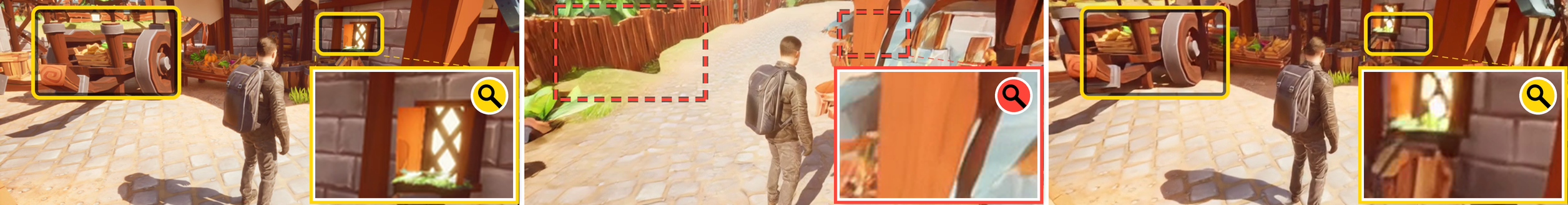} \\
\includegraphics[width=0.48\linewidth]{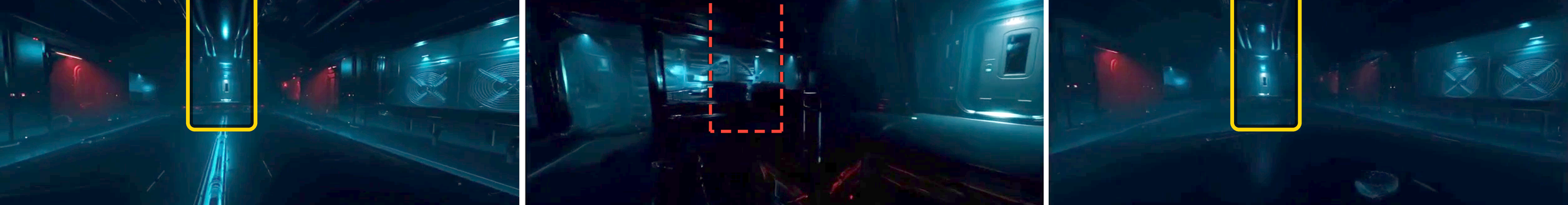} & \includegraphics[width=0.48\linewidth]{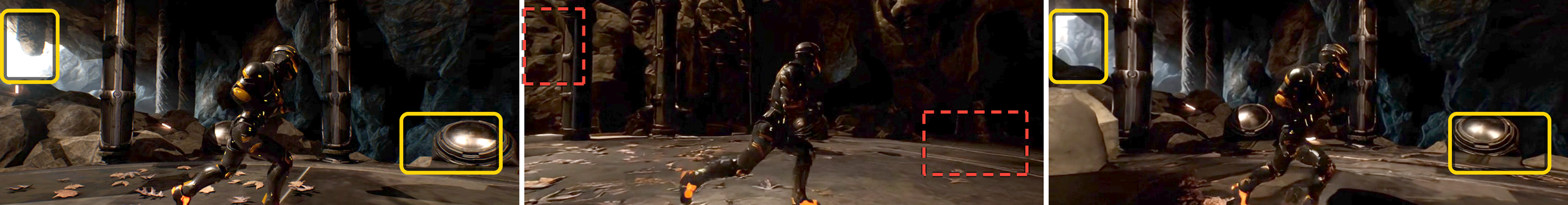} \\
\includegraphics[width=0.48\linewidth]{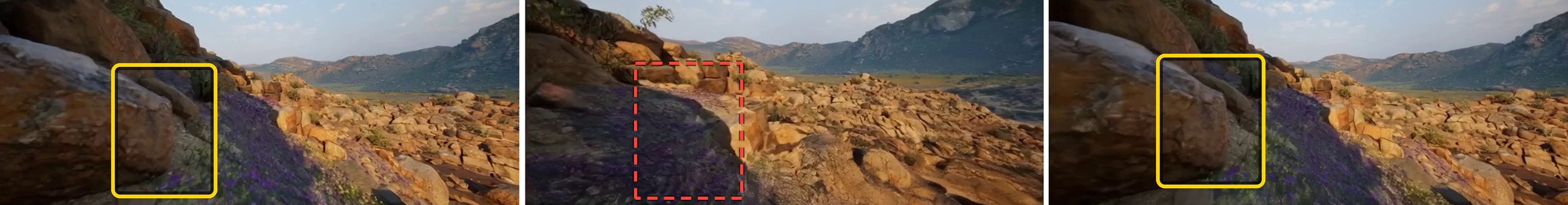} & \includegraphics[width=0.48\linewidth]{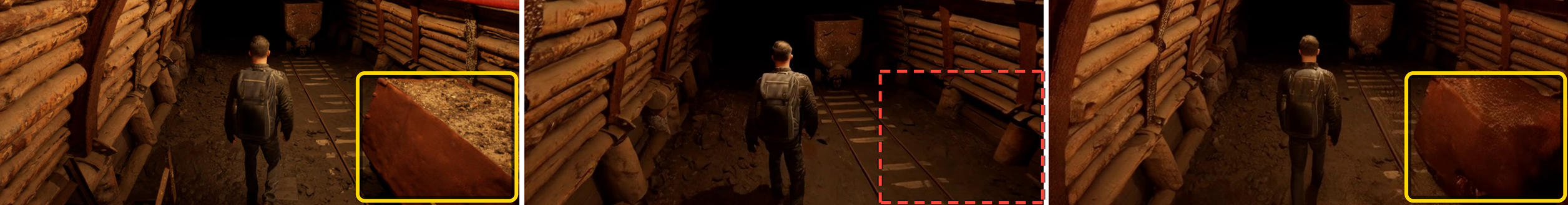} \\
\includegraphics[width=0.48\linewidth]{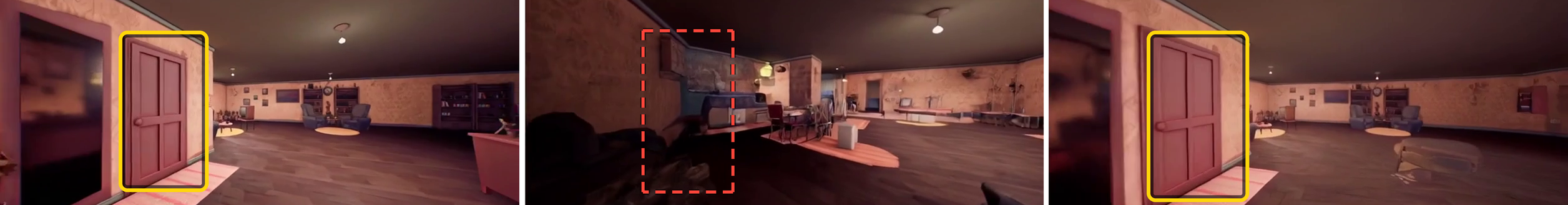} & \includegraphics[width=0.48\linewidth]{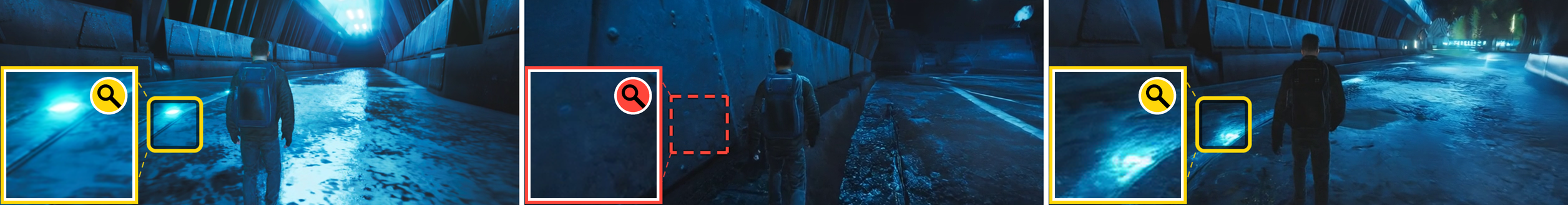} \\
\includegraphics[width=0.48\linewidth]{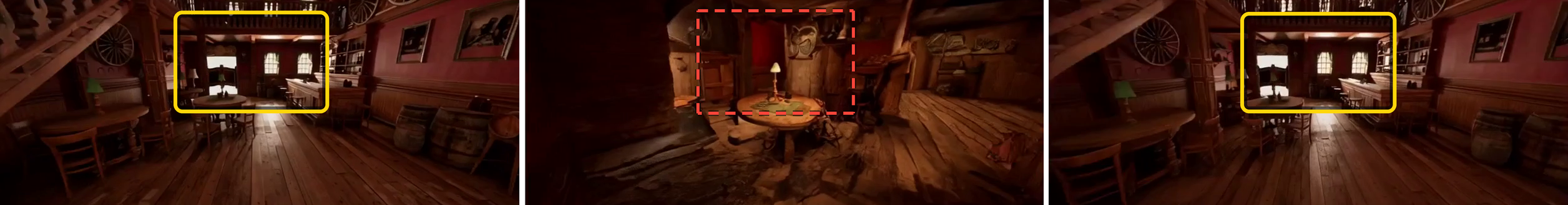} & \includegraphics[width=0.48\linewidth]{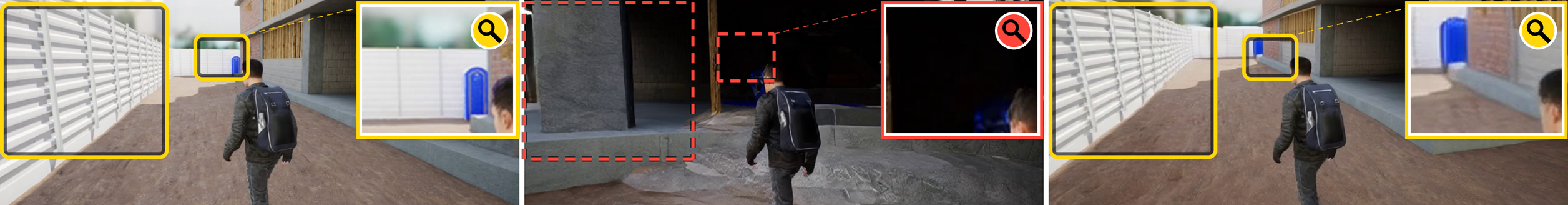} \\[3pt]
\multicolumn{2}{c}{\scriptsize
\tikz[baseline=-0.55ex]\draw[figyel,line width=1.2pt,rounded corners=1pt] (0,-0.09) rectangle (0.36,0.13);~Revisited landmark\qquad
\tikz[baseline=-0.55ex]\draw[figred,line width=1.2pt,dash pattern=on 2pt off 1.2pt] (0,-0.09) rectangle (0.36,0.13);~Missing or displaced\qquad
\tikz[baseline=-0.55ex]{\fill[figyel] (0.13,0.02) circle (0.13);\draw[line width=0.6pt] (0.10,0.05) circle (0.05);\draw[line width=0.8pt] (0.14,0.01)--(0.19,-0.04);}~Zoom-in} \\
\end{tabular}
\caption{\textbf{\method keeps revisited landmarks in place after long rollouts.}
Revisits on first-person (left) and third-person (right) MIND. Each strip shows, from left to right, the ground truth at the revisit, GIM-World run from its released checkpoint under our protocol, and \method, at the same frame. The second row is brightened equally in all three columns for visibility.}
\label{fig:qual}
\end{figure*}

\subsection{Experimental setup}
\label{sec:exp_setup}

\paragraph{Dataset and protocol.}
We evaluate on MIND~\cite{ye2026mind}, a benchmark of Unreal Engine~5 videos recorded at 1080p and 24\,fps. It contains 100 first-person and 100 third-person clips. All clips share the same action space, consisting of four movement keys and four camera-rotation keys. The trajectories return to previously visited regions, so the benchmark tests whether a model remembers what it has seen. Following the official protocol, we split the clips of each view equally into training and test sets and train a separate model for each view. For each test clip, the frames up to a designated \emph{mark time} (approximately one quarter into the clip) provide the initial context. We then generate the remainder of the clip autoregressively, conditioned on the ground-truth actions, in chunks of 20 latents. Ground-truth frames are provided only before the mark time. After the mark time, only generated frames enter the history. We report results averaged over three random seeds.

\paragraph{Baselines.}
Following GIM-World~\cite{wei2026gim}, we compare against explicit-memory methods (Matrix-Game~2.0~\cite{he2025matrixgame2}, MIND-World~\cite{ye2026mind}, FramePack~\cite{zhang2025framepack}, CaM~\cite{yu2025cam}) and implicit-memory methods (SSM~\cite{yu2025videossm}, GIM-World). Results for Matrix-Game~2.0 and MIND-World are taken from MIND, and those for the other baselines from GIM-World, except for two visual metrics of GIM-World, which we compute using our reproduction. GIM-World retrains FramePack, CaM, and SSM with a shared Wan2.1 backbone, training data, schedule, and a memory-token budget matching the patch-token count of 20 latent frames. As a controlled baseline, we remove patch-level memory (PM) from \method. This variant, \nmiwo, shares the backbone, training data, recipe, training steps, and random seeds of \method, and builds its canvas from frame-level memory only.

\paragraph{Implementation details.}
We fine-tune all weights of Wan2.1-T2V-1.3B~\cite{wan2025}, generating each chunk with 20 context frames. Anchoring is active during the first 10 of 50 denoising steps ($\sigma_{\mathrm{hi}}{=}0.952$). For the self-generated memory curriculum, $p_t$ decreases linearly from 1 to 0.3 over the first 2{,}000 training steps, and cached rollouts are refreshed every 2{,}000 steps. We train for 8{,}000 steps with a learning rate of $10^{-5}$ and a batch size of 32 on four H100 GPUs.

\paragraph{Metrics.}
We evaluate three aspects of the generated videos.
(1)~\emph{Memory consistency} is measured against the ground-truth video by MSE, PSNR, SSIM~\cite{wang2004ssim}  and LPIPS~\cite{zhang2018unreasonable}, averaged over all frames after the mark time at 720p, following the official MIND protocol.
(2)~\emph{Action accuracy} is measured by the relative translation and rotation errors of the camera trajectories recovered from the generated videos with ViPE~\cite{huang2025vipe}.
(3)~\emph{Visual quality} is measured by the LAION aesthetic and MUSIQ~\cite{ke2021musiq} imaging scores, as in VBench~\cite{huang2024vbench}.

\subsection{Comparison with state-of-the-art methods}
\label{sec:exp_sota}

\paragraph{Quantitative results.}
\Cref{tab:main} shows that \method achieves the best memory consistency on first-person MIND.
It improves PSNR over GIM-World, from 13.40 to 17.09\,dB, and also achieves the best results on the other three memory metrics.
By reprojecting retrieved observations onto the target view, \method provides explicit spatial guidance that anchors previously observed regions early in denoising.
The comparison with CaM, which shares our backbone and training setup, helps isolate the contribution of this anchoring mechanism.
Our context-only model differs from CaM mainly in the retrieval of \cref{eq:ctx}; in the controlled setting of \cref{tab:access}, adding the anchored canvas to it improves PSNR by 0.9\,dB even without training.
Patch-level memory provides additional gains over \nmiwo, improving all four memory-consistency metrics, including a 0.27\,dB gain in PSNR.
Our models also achieve the lowest translation and rotation errors, likely because the canvas, reprojected into the target view, carries the geometry of the static scene.

On third-person MIND, \method also achieves the best memory consistency, with 14.63\,dB PSNR compared to 13.58\,dB for GIM-World, but its action errors are higher than those of GIM-World.
This is probably because the canvas assumes a static scene, while in third-person views the moving character occupies a large part of the frame and can be anchored to outdated positions.

\paragraph{Qualitative results.}
\label{sec:exp_qual}
\Cref{fig:qual} compares revisits after long rollouts.
GIM-World often misses or displaces landmarks observed earlier, such as pipes, doors and rock formations.
\method keeps them at their ground-truth positions, even where fine texture differs, as expected when memory fixes the layout and the prior forms the detail.

\subsection{Ablation study}
\label{sec:exp_ablation}

\begin{table}[h]
\centering
\caption{\textbf{The canvas is more effective as an anchor than as a context frame.}
In all ablations, we apply the same canvas without additional training to a model trained with context frames only (\cref{sec:retrieval}), using the training recipe of \method, on all 50 first-person test clips.
Results are measured on 20-second rollouts after the mark time and averaged over three seeds.
Img.\ and Aes.\ denote imaging and aesthetic scores, respectively.}
\label{tab:access}
\small
\setlength{\tabcolsep}{1.8pt}
\begin{tabular}{lccccc}
\toprule
Canvas use & PSNR$\uparrow$ & SSIM$\uparrow$ & LPIPS$\downarrow$ & Img.$\uparrow$ & Aes.$\uparrow$ \\
\midrule
Context frames only & 15.36 & \underline{0.516} & \underline{0.474} & \textbf{0.522} & \textbf{0.590} \\
Read as context frame & 14.69 & 0.484 & 0.552 & 0.466 & 0.530 \\
Anchored & \textbf{16.27} & \textbf{0.539} & \textbf{0.458} & \underline{0.503} & \underline{0.574} \\
Read and anchored & \underline{15.50} & 0.500 & 0.557 & 0.416 & 0.483 \\
\bottomrule
\end{tabular}
\vspace{-3mm} 
\end{table}

\paragraph{Anchoring \vs reading the canvas.}
\label{sec:exp_access}
To test how the canvas should be used, we take a model trained with the context frames of \cref{sec:retrieval} only and apply the same canvas without additional training, either as an extra context frame, anchored, or both (\cref{tab:access}).
Anchoring improves PSNR by 0.91\,dB. In contrast, reading the canvas lowers PSNR by 0.67\,dB, even though it is aligned with the target view and the model is trained to read context frames.
When the canvas is read as a context frame, its holes and reprojection artifacts can propagate into the generated details through attention throughout denoising.
By contrast, anchoring applies the canvas only during early denoising, when the coarse scene structure is established (\cref{sec:schedule}). The combined setting supports this distinction: it retains part of the PSNR gain from anchoring but yields the worst perceptual scores.

\begin{table}[h]
\centering
\caption{\textbf{Anchoring helps most once the history is self-generated.} PSNR of \cref{tab:access}, split into thirds of the 20-second rollout.}
\label{tab:rollout}
\small
\setlength{\tabcolsep}{5pt}
\begin{tabular}{lccc}
\toprule
Canvas use & Early & Middle & Late \\
\midrule
Context frames only & \underline{16.14} & 14.70 & 15.25 \\
Read as context frame & 14.86 & 14.21 & 15.00 \\
Anchored & \textbf{16.39} & \textbf{15.89} & \textbf{16.53} \\
Read and anchored & 15.36 & \underline{15.13} & \underline{16.01} \\
\midrule
$\Delta$ (anchored) & $+$0.25 & $+$1.19 & $+$1.28 \\
\bottomrule
\end{tabular}
\vspace{-3mm}
\end{table}

\paragraph{Memory consistency over the rollout.}
\label{sec:exp_analysis}
\Cref{tab:rollout} splits the rollouts of \cref{tab:access} into thirds.
Anchoring yields little gain in the first third, when the history still holds the ground-truth frames before the mark time.
In the later thirds, when the history is mostly self-generated, anchoring improves PSNR by more than 1.1\,dB.
It also keeps PSNR nearly stable throughout the rollout, whereas the context-only model drops by 1.4\,dB in the middle third.
Reading the canvas is most harmful in the first third, when the context frames alone already provide accurate information.

\begin{table}[t]
\centering
\caption{\textbf{Covered and uncovered patches both improve.} PSNR per region in the setting of \cref{tab:access}. Area: share of the frame. Reprojected and filled: covered patches from frame and patch-level memory.}
\label{tab:region}
\small
\setlength{\tabcolsep}{4pt}
\begin{tabular}{lcccc}
\toprule
Region & Area (\%) & None & Anchored & $\Delta$ \\
\midrule
Whole frame & 100.0 & 15.36 & 16.27 & $+$0.91 \\
\midrule
Covered & 59.5 & 15.20 & 16.22 & $+$1.02 \\
Reprojected & 37.7 & 15.49 & 16.54 & $+$1.06 \\
Filled & 21.8 & 15.25 & 16.32 & $+$1.07 \\
\midrule
Uncovered & 40.5 & 15.98 & 16.80 & $+$0.82 \\
\bottomrule
\end{tabular}
\vspace{-3mm}
\end{table}

\paragraph{Gain across patch regions.}
\label{sec:exp_patch}
\Cref{tab:region} breaks down the PSNR gain from anchoring across patch regions.
Covered patches gain 1.02\,dB, and filled patches gain as much as reprojected ones.
Patch-level memory therefore contributes mainly by expanding spatial coverage. It increases the covered share of the frame from 37.7\% to 59.5\%.
This is consistent with the gain of \method over \nmiwo in \cref{tab:main}.
Uncovered patches still gain 0.82\,dB, suggesting that anchoring the surrounding layout also helps the generator complete regions without memory.

\begin{table}[h]
\centering
\caption{\textbf{Weaker context retrieval leaves more room for anchoring.} PSNR of the first generated chunk, with the source frame of \cref{eq:source}.}
\label{tab:ctxret}
\small
\setlength{\tabcolsep}{4pt}
\begin{tabular}{lccc}
\toprule
Context retriever & None & Anchored & $\Delta$ \\
\midrule
Recency & 16.64 & 17.44 & $+$0.81 \\
Uniform & 16.91 & 17.65 & $+$0.74 \\
Pose-nearest & \underline{17.81} & \underline{17.97} & $+$0.16 \\
FoV score, position only & 16.61 & 17.56 & $+$0.95 \\
FoV score, \cref{eq:ctx} (ours) & \textbf{18.23} & \textbf{18.31} & $+$0.08 \\
\bottomrule
\end{tabular}
\vspace{-3mm}
\end{table}

\paragraph{Gain across context retrievers.}
\label{sec:exp_retrieval}
\Cref{tab:ctxret} compares the context retrieval of \cref{eq:ctx} with four alternatives: the most recent frames, uniformly sampled frames, frames with the closest cameras, and \cref{eq:ctx} without its direction term $\mathbf{f}_i^{\top}\mathbf{f}_t$, which ranks frames by camera position only.
Without anchoring, \cref{eq:ctx} performs best, outperforming the alternatives by at least 0.4\,dB, and removing its direction term reduces PSNR by 1.6\,dB.
Anchoring improves PSNR with every retriever, by up to 0.95\,dB when retrieval is weak.
With \cref{eq:ctx}, the gain is small on the first chunk because the retrieved context frames already cover the target, but it grows later in the rollout (\cref{tab:rollout}).

\begin{table}[h]
\centering
\caption{\textbf{Memory should act only on the early denoising steps.} PSNR of the first generated chunk when anchoring covers the first $K$ of 50 steps (threshold $\sigma_{\mathrm{hi}}$ of \cref{eq:schedule}), with annealed ($\gamma{=}1$) or constant ($\gamma{=}0$) strength. Without anchoring: 18.23\,dB.}
\label{tab:schedule}
\small
\setlength{\tabcolsep}{5pt}
\begin{tabular}{lccc}
\toprule
Window & $\sigma_{\mathrm{hi}}$ & Annealed & Constant \\
\midrule
$K{=}1$ (initial state) & 1.000 & 18.22 & -- \\
$K{=}10$ & 0.952 & \textbf{18.37} & \underline{18.35} \\
$K{=}20$ & 0.891 & 17.99 & 17.94 \\
$K{=}30$ & 0.784 & 17.65 & 17.59 \\
\bottomrule
\end{tabular}
\vspace{-3mm}
\end{table}

\paragraph{Anchoring schedule.}
\label{sec:exp_schedule}
\Cref{tab:schedule} evaluates different anchoring windows and compares annealed and constant anchoring strengths.
Anchoring the first step only has limited effect, since later steps overwrite it.
Anchoring the first 10 steps is best, whereas longer windows fall below no anchoring, to 17.65\,dB at $K{=}30$.
This supports the premise of \cref{sec:schedule}: memory helps establish the coarse scene layout but harms once its errors reach the detail.
Annealing is slightly better than a constant strength for each window, and its advantage grows with the window, from 0.02 to 0.06\,dB, as it weakens anchoring when denoising moves toward detail.

\paragraph{Efficiency.}
Anchoring adds no tokens or parameters, so on one H100 denoising a chunk for 50 steps takes 283.5\,s, close to the 282.2\,s with context frames alone.
Building the canvas, including depth estimation, adds 5.7\,s per chunk, so memory adds about 2.5\% to the generation time.

\subsection{Limitations}
\label{sec:exp_limits}
\method assumes that a revisited region has not changed; if an object has moved, anchoring imposes outdated content.
The canvas also inherits errors of monocular depth and camera poses.
Anchoring only acts on covered patches, so regions never observed before still rely entirely on the generator.
Future work could explore adapting anchoring to patch reliability and updating memory as scenes change.

\section{Conclusion}
\label{sec:conclusion}

We introduced \method, which turns reprojected history into a direct constraint on video denoising.
Its memory canvas combines a coherent frame-level reference with complementary patches to preserve previously observed scene content.
Experiments show that early anchoring improves consistency over reading the same canvas as context, while later steps refine visual details.
On first-person MIND, \method achieves 17.09\,dB PSNR, improving over GIM-World by 3.69\,dB without architectural changes, and it also leads on all memory metrics in the third-person setting.

{
    \small
    \bibliographystyle{ieeenat_fullname}
    \bibliography{main}

@String(CVPR= {IEEE Conf. Comput. Vis. Pattern Recog.})

@String(ICCV= {Int. Conf. Comput. Vis.})

@String(NIPS= {Adv. Neural Inform. Process. Syst.})

@String(ICLR = {Int. Conf. Learn. Represent.})

@String(CVPR  = {CVPR})

@String(ICCV  = {ICCV})

@String(NIPS  = {NeurIPS})

@String(ICLR  = {ICLR})

@article{wei2026gim,
  author  = {Zhengxuan Wei and Xu Guo and Xinghui Li and Xunzhi Xiang and Min Wei and Yiran Zhu and Qiulin Wang and Xintao Wang and Pengfei Wan and Xiangwang Hou and Qi Fan},
  title   = {Geometry-Aware Implicit Memory for Video World Models},
  journal = {arXiv preprint arXiv:2606.02436},
  year    = {2026}
}

@article{ye2026mind,
  author  = {Yixuan Ye and Xuanyu Lu and Yuxin Jiang and Yuchao Gu and Rui Zhao and Qiwei Liang and Jiachun Pan and Fengda Zhang and Weijia Wu and Alex Jinpeng Wang},
  title   = {{MIND}: Benchmarking Memory Consistency and Action Control in World Models},
  journal = {arXiv preprint arXiv:2602.08025},
  year    = {2026}
}

@inproceedings{yu2025cam,
  title={Context as memory: Scene-consistent interactive long video generation with memory retrieval},
  author={Yu, Jiwen and Bai, Jianhong and Qin, Yiran and Liu, Quande and Wang, Xintao and Wan, Pengfei and Zhang, Di and Liu, Xihui},
  booktitle={Proceedings of the SIGGRAPH Asia 2025 Conference Papers},
  pages={1--11},
  year={2025}
}

@inproceedings{meng2022sdedit,
  author    = {Chenlin Meng and Yutong He and Yang Song and Jiaming Song and Jiajun Wu and Jun-Yan Zhu and Stefano Ermon},
  title     = {{SDEdit}: Guided Image Synthesis and Editing with Stochastic Differential Equations},
  booktitle = ICLR,
  year      = {2022}
}

@inproceedings{lugmayr2022repaint,
  author    = {Andreas Lugmayr and Martin Danelljan and Andres Romero and Fisher Yu and Radu Timofte and Luc Van Gool},
  title     = {{RePaint}: Inpainting using Denoising Diffusion Probabilistic Models},
  booktitle = CVPR,
  year      = {2022}
}

@article{wan2025,
  author  = {{Team Wan}},
  title   = {Wan: Open and Advanced Large-Scale Video Generative Models},
  journal = {arXiv preprint arXiv:2503.20314},
  year    = {2025}
}

@inproceedings{lipman2023flow,
  author    = {Yaron Lipman and Ricky T. Q. Chen and Heli Ben-Hamu and Maximilian Nickel and Matt Le},
  title     = {Flow Matching for Generative Modeling},
  booktitle = ICLR,
  year      = {2023}
}

@article{zhang2025framepack,
  author  = {Lvmin Zhang and Shengqu Cai and Muyang Li and Gordon Wetzstein and Maneesh Agrawala},
  title   = {Frame Context Packing and Drift Prevention in Next-Frame-Prediction Video Diffusion Models},
  journal = {arXiv preprint arXiv:2504.12626},
  year    = {2025},
  doi     = {10.48550/arXiv.2504.12626}
}

@article{he2025matrixgame2,
  author  = {He, Xianglong and Peng, Chunli and Liu, Zexiang and Wang, Boyang and Zhang, Yifan and Cui, Qi and Kang, Fei and Jiang, Biao and An, Mengyin and Ren, Yangyang and Xu, Baixin and Guo, Hao-Xiang and Gong, Kaixiong and Wu, Size and Li, Wei and Song, Xuchen and Liu, Yang and Li, Yangguang and Zhou, Yahui},
  title   = {{Matrix-Game 2.0}: An Open-Source, Real-Time, and Streaming Interactive World Model},
  journal = {arXiv preprint arXiv:2508.13009},
  year    = {2025}
}

@inproceedings{po2025ssm,
  author    = {Ryan Po and Yotam Nitzan and Richard Zhang and Berlin Chen and Tri Dao and Eli Shechtman and Gordon Wetzstein and Xun Huang},
  title     = {Long-Context State-Space Video World Models},
  booktitle = ICCV,
  year      = {2025}
}

@inproceedings{you2025nvssolver,
  author    = {Meng You and Zhiyu Zhu and Hui Liu and Junhui Hou},
  title     = {{NVS-Solver}: Video Diffusion Model as Zero-Shot Novel View Synthesizer},
  booktitle = ICLR,
  year      = {2025}
}

@inproceedings{hou2025camtrol,
  author    = {Chen Hou and Zhibo Chen},
  title     = {Training-Free Camera Control for Video Generation},
  booktitle = ICLR,
  year      = {2025}
}

@article{yu2026mosaicmem,
  author  = {Wei Yu and Runjia Qian and Yumeng Li and Liquan Wang and Songheng Yin and Sri Siddarth Chakaravarthy P and Dennis Anthony and Yang Ye and Yidi Li and Weiwei Wan and Animesh Garg},
  title   = {{MosaicMem}: Hybrid Spatial Memory for Controllable Video World Models},
  journal = {arXiv preprint arXiv:2603.17117},
  year    = {2026}
}

@article{alaya2026alayaworld,
  author  = {{AlayaWorld Team}},
  title   = {{AlayaWorld}: Interactive Long-Horizon World Modeling -- Full Technical Report},
  journal = {arXiv preprint arXiv:2607.18367},
  year    = {2026}
}

@inproceedings{ren2025gen3c,
  author    = {Xuanchi Ren and Tianchang Shen and Jiahui Huang and Huan Ling and Yifan Lu and Merlin Nimier-David and Thomas M{\"u}ller and Alexander Keller and Sanja Fidler and Jun Gao},
  title     = {{GEN3C}: {3D}-Informed World-Consistent Video Generation with Precise Camera Control},
  booktitle = CVPR,
  year      = {2025}
}

@inproceedings{li2025vmem,
  author    = {Runjia Li and Philip Torr and Andrea Vedaldi and Tomas Jakab},
  title     = {{VMem}: Consistent Interactive Video Scene Generation with Surfel-Indexed View Memory},
  booktitle = ICCV,
  year      = {2025}
}

@inproceedings{xiao2025worldmem,
  author    = {Zeqi Xiao and Yushi Lan and Yifan Zhou and Wenqi Ouyang and Shuai Yang and Yanhong Zeng and Xingang Pan},
  title     = {{WorldMem}: Long-term Consistent World Simulation with Memory},
  booktitle = NIPS,
  year      = {2025}
}

@article{oshima2025worldpack,
  author  = {Yuta Oshima and Yusuke Iwasawa and Masahiro Suzuki and Yutaka Matsuo and Hiroki Furuta},
  title   = {{WorldPack}: Compressed Memory Improves Spatial Consistency in Video World Modeling},
  journal = {arXiv preprint arXiv:2512.02473},
  year    = {2025}
}

@article{wu2026infiniteworld,
  author  = {Ruiqi Wu and Xuanhua He and Meng Cheng and Tianyu Yang and Yong Zhang and Zhuoliang Kang and Xunliang Cai and Xiaoming Wei and Chunle Guo and Chongyi Li and Ming-Ming Cheng},
  title   = {{Infinite-World}: Scaling Interactive World Models to 1000-Frame Horizons via Pose-Free Hierarchical Memory},
  journal = {arXiv preprint arXiv:2602.02393},
  year    = {2026}
}

@article{wang2026anchorweave,
  author  = {Zun Wang and Han Lin and Jaehong Yoon and Jaemin Cho and Yue Zhang and Mohit Bansal},
  title   = {{AnchorWeave}: World-Consistent Video Generation with Retrieved Local Spatial Memories},
  journal = {arXiv preprint arXiv:2602.14941},
  year    = {2026}
}

@article{yu2026grome,
  author  = {Fang Yu and Xiaoxue Wu and Haiyu Zhang and Yangfu Li and Botong Zhao and Yu Qiao and Tianfan Xue and Yue Lu and Xinyuan Chen},
  title   = {{GROME}: Grounding Factorized Memory into Video World Models},
  journal = {arXiv preprint arXiv:2610.39812},
  year    = {2026}
}

@inproceedings{lin2026da3,
  author    = {Haotong Lin and Sili Chen and Jun Hao Liew and Donny Y. Chen and Zhenyu Li and Yang Zhao and Sida Peng and Hengkai Guo and Xiaowei Zhou and Guang Shi and Jiashi Feng and Bingyi Kang},
  title     = {Depth Anything 3: Recovering the Visual Space from Any Views},
  booktitle = {International Conference on Learning Representations (ICLR)},
  year      = {2026}
}

@inproceedings{chou2026captain,
  title={Captain safari: A world engine with pose-aligned 3D memory},
  author={Chou, Yu-Cheng and Wang, Xingrui and Li, Yitong and Wang, Jiahao and Liu, Hanting and Xie, Cihang and Yuille, Alan and Xiao, Junfei},
  booktitle={Proceedings of the IEEE/CVF Conference on Computer Vision and Pattern Recognition},
  pages={25347--25357},
  year={2026}
}

@article{yu2025videossm,
  title={{VideoSSM}: Autoregressive Long Video Generation with Hybrid State-Space Memory},
  author={Yu, Yifei and Wu, Xiaoshan and Hu, Xinting and Hu, Tao and Sun, Yangtian and Lyu, Xiaoyang and Wang, Bo and Ma, Lin and Ma, Yuewen and Wang, Zhongrui and others},
  journal={arXiv preprint arXiv:2512.04519},
  year={2025}
}

@article{huang2025vipe,
  title={Vipe: Video pose engine for 3d geometric perception},
  author={Huang, Jiahui and Zhou, Qunjie and Rabeti, Hesam and Korovko, Aleksandr and Ling, Huan and Ren, Xuanchi and Shen, Tianchang and Gao, Jun and Slepichev, Dmitry and Lin, Chen-Hsuan and others},
  journal={arXiv preprint arXiv:2508.10934},
  year={2025}
}

@article{huang2025memory,
  title={Memory Forcing: Spatio-Temporal Memory for Consistent Scene Generation on Minecraft},
  author={Huang, Junchao and Hu, Xinting and Han, Boyao and Shi, Shaoshuai and Tian, Zhuotao and He, Tianyu and Jiang, Li},
  journal={arXiv preprint arXiv:2510.03198},
  year={2025}
}

@article{lu2024genex,
  title={Genex: Generating an explorable world},
  author={Lu, Taiming and Shu, Tianmin and Xiao, Junfei and Ye, Luoxin and Wang, Jiahao and Peng, Cheng and Wei, Chen and Khashabi, Daniel and Chellappa, Rama and Yuille, Alan and others},
  journal={arXiv preprint arXiv:2412.09624},
  year={2024}
}

@article{gao2025adaworld,
  title={Adaworld: Learning adaptable world models with latent actions},
  author={Gao, Shenyuan and Zhou, Siyuan and Du, Yilun and Zhang, Jun and Gan, Chuang},
  journal={arXiv preprint arXiv:2503.18938},
  year={2025}
}

@article{wang2025evoworld,
  title={EvoWorld: Evolving Panoramic World Generation with Explicit 3D Memory},
  author={Wang, Jiahao and Ye, Luoxin and Lu, TaiMing and Xiao, Junfei and Zhang, Jiahan and Guo, Yuxiang and Liu, Xijun and Chellappa, Rama and Peng, Cheng and Yuille, Alan and others},
  journal={arXiv preprint arXiv:2510.01183},
  year={2025}
}

@article{huang2025self,
  title={Self Forcing: Bridging the Train-Test Gap in Autoregressive Video Diffusion},
  author={Huang, Xun and Li, Zhengqi and He, Guande and Zhou, Mingyuan and Shechtman, Eli},
  journal={arXiv preprint arXiv:2506.08009},
  year={2025}
}

@article{wu2025geometry,
  title={Geometry forcing: Marrying video diffusion and 3d representation for consistent world modeling},
  author={Wu, Haoyu and Wu, Diankun and He, Tianyu and Guo, Junliang and Ye, Yang and Duan, Yueqi and Bian, Jiang},
  journal={arXiv preprint arXiv:2507.07982},
  year={2025}
}

@article{chen2024diffusion,
  title={Diffusion forcing: Next-token prediction meets full-sequence diffusion},
  author={Chen, Boyuan and Mart{\'\i} Mons{\'o}, Diego and Du, Yilun and Simchowitz, Max and Tedrake, Russ and Sitzmann, Vincent},
  journal={Advances in Neural Information Processing Systems},
  volume={37},
  pages={24081--24125},
  year={2024}
}

@inproceedings{yin2025slow,
  title={From slow bidirectional to fast autoregressive video diffusion models},
  author={Yin, Tianwei and Zhang, Qiang and Zhang, Richard and Freeman, William T and Durand, Fredo and Shechtman, Eli and Huang, Xun},
  booktitle={Proceedings of the Computer Vision and Pattern Recognition Conference},
  pages={22963--22974},
  year={2025}
}

@article{song2025history,
  title={History-guided video diffusion},
  author={Song, Kiwhan and Chen, Boyuan and Simchowitz, Max and Du, Yilun and Tedrake, Russ and Sitzmann, Vincent},
  journal={arXiv preprint arXiv:2502.06764},
  year={2025}
}

@inproceedings{liu2021infinite,
  title={Infinite nature: Perpetual view generation of natural scenes from a single image},
  author={Liu, Andrew and Tucker, Richard and Jampani, Varun and Makadia, Ameesh and Snavely, Noah and Kanazawa, Angjoo},
  booktitle={Proceedings of the IEEE/CVF International Conference on Computer Vision},
  pages={14458--14467},
  year={2021}
}

@article{yu2025gamefactory,
  title={Gamefactory: Creating new games with generative interactive videos},
  author={Yu, Jiwen and Qin, Yiran and Wang, Xintao and Wan, Pengfei and Zhang, Di and Liu, Xihui},
  journal={arXiv preprint arXiv:2501.08325},
  year={2025}
}

@article{cami2v,
  title={Cami2v: Camera-controlled image-to-video diffusion model},
  author={Zheng, Guangcong and Li, Teng and Jiang, Rui and Lu, Yehao and Wu, Tao and Li, Xi},
  journal={arXiv preprint arXiv:2410.15957},
  year={2024}
}

@inproceedings{li2025realcam,
  title={Realcam-i2v: Real-world image-to-video generation with interactive complex camera control},
  author={Li, Teng and Zheng, Guangcong and Jiang, Rui and Zhan, Shuigen and Wu, Tao and Lu, Yehao and Lin, Yining and Deng, Chuanyun and Xiong, Yepan and Chen, Min and others},
  booktitle={Proceedings of the IEEE/CVF International Conference on Computer Vision},
  pages={28785--28796},
  year={2025}
}

@article{viewcrafter,
  title={Viewcrafter: Taming video diffusion models for high-fidelity novel view synthesis},
  author={Yu, Wangbo and Xing, Jinbo and Yuan, Li and Hu, Wenbo and Li, Xiaoyu and Huang, Zhipeng and Gao, Xiangjun and Wong, Tien-Tsin and Shan, Ying and Tian, Yonghong},
  journal={arXiv preprint arXiv:2409.02048},
  year={2024}
}

@article{voyager,
  title={Voyager: Long-Range and World-Consistent Video Diffusion for Explorable 3D Scene Generation},
  author={Huang, Tianyu and Zheng, Wangguandong and Wang, Tengfei and Liu, Yuhao and Wang, Zhenwei and Wu, Junta and Jiang, Jie and Li, Hui and Lau, Rynson WH and Zuo, Wangmeng and others},
  journal={arXiv preprint arXiv:2506.04225},
  year={2025}
}

@inproceedings{zhou2025latent,
  title={Latent-Reframe: Enabling Camera Control for Video Diffusion Models without Training},
  author={Zhou, Zhenghong and An, Jie and Luo, Jiebo},
  booktitle={Proceedings of the IEEE/CVF International Conference on Computer Vision},
  pages={12779--12789},
  year={2025}
}

@inproceedings{zhang2018unreasonable,
  title={The unreasonable effectiveness of deep features as a perceptual metric},
  author={Zhang, Richard and Isola, Phillip and Efros, Alexei A and Shechtman, Eli and Wang, Oliver},
  booktitle={Proceedings of the IEEE conference on computer vision and pattern recognition},
  pages={586--595},
  year={2018}
}

@article{hong2025relic,
  title={RELIC: Interactive Video World Model with Long-Horizon Memory},
  author={Hong, Yicong and Mei, Yiqun and Ge, Chongjian and Xu, Yiran and Zhou, Yang and Bi, Sai and Hold-Geoffroy, Yannick and Roberts, Mike and Fisher, Matthew and Shechtman, Eli and others},
  journal={arXiv preprint arXiv:2512.04040},
  year={2025}
}

@article{sun2025worldplay,
  title={WorldPlay: Towards Long-Term Geometric Consistency for Real-Time Interactive World Modeling},
  author={Sun, Wenqiang and Zhang, Haiyu and Wang, Haoyuan and Wu, Junta and Wang, Zehan and Wang, Zhenwei and Wang, Yunhong and Zhang, Jun and Wang, Tengfei and Guo, Chunchao},
  journal={arXiv preprint arXiv:2512.14614},
  year={2025}
}

@article{wu2025video,
  title={Video World Models with Long-term Spatial Memory},
  author={Wu, Tong and Yang, Shuai and Po, Ryan and Xu, Yinghao and Liu, Ziwei and Lin, Dahua and Wetzstein, Gordon},
  journal={arXiv preprint arXiv:2506.05284},
  year={2025}
}

@inproceedings{bruce2024genie,
  title={Genie: Generative Interactive Environments},
  author={Bruce, Jake and Dennis, Michael and Edwards, Ashley and Parker-Holder, Jack and Shi, Yuge and Hughes, Edward and others},
  booktitle={ICML},
  year={2024}
}

@inproceedings{valevski2025gamengen,
  title={Diffusion Models Are Real-Time Game Engines},
  author={Valevski, Dani and Leviathan, Yaniv and Arar, Moab and Fruchter, Shlomi},
  booktitle={ICLR},
  year={2025}
}

@inproceedings{choi2022perception,
  title={Perception Prioritized Training of Diffusion Models},
  author={Choi, Jooyoung and Lee, Jungbeom and Shin, Chaehun and Kim, Sungwon and Kim, Hyunwoo and Yoon, Sungroh},
  booktitle={CVPR},
  year={2022}
}

@article{balaji2022ediffi,
  title={{eDiff-I}: Text-to-Image Diffusion Models with an Ensemble of Expert Denoisers},
  author={Balaji, Yogesh and Nah, Seungjun and Huang, Xun and Vahdat, Arash and Song, Jiaming and Zhang, Qinsheng and Kreis, Karsten and Aittala, Miika and Aila, Timo and Laine, Samuli and Catanzaro, Bryan and Karras, Tero and Liu, Ming-Yu},
  journal={arXiv preprint arXiv:2211.01324},
  year={2022}
}

@inproceedings{peebles2023dit,
  title={Scalable Diffusion Models with Transformers},
  author={Peebles, William and Xie, Saining},
  booktitle={ICCV},
  year={2023}
}

@article{wang2004ssim,
  title={Image Quality Assessment: From Error Visibility to Structural Similarity},
  author={Wang, Zhou and Bovik, Alan C. and Sheikh, Hamid R. and Simoncelli, Eero P.},
  journal={IEEE Transactions on Image Processing},
  volume={13},
  number={4},
  pages={600--612},
  year={2004}
}

@inproceedings{ke2021musiq,
  title={{MUSIQ}: Multi-scale Image Quality Transformer},
  author={Ke, Junjie and Wang, Qifei and Wang, Yilin and Milanfar, Peyman and Yang, Feng},
  booktitle={ICCV},
  year={2021}
}

@inproceedings{huang2024vbench,
  title={{VBench}: Comprehensive Benchmark Suite for Video Generative Models},
  author={Huang, Ziqi and He, Yinan and Yu, Jiashuo and Zhang, Fan and Si, Chenyang and Jiang, Yuming and Zhang, Yuanhan and Wu, Tianxing and Jin, Qingyang and Chanpaisit, Nattapol and Wang, Yaohui and Chen, Xinyuan and Wang, Limin and Lin, Dahua and Qiao, Yu and Liu, Ziwei},
  booktitle={CVPR},
  year={2024}
}
}

\end{document}